\documentclass[sigconf]{acmart}
\usepackage{microtype}\microtypesetup{expansion=false,protrusion=false}

\usepackage{booktabs} 
\usepackage{amsmath}
\usepackage[ruled,vlined]{algorithm2e}
\usepackage{multirow}
\usepackage{todonotes}
\setcopyright{rightsretained}

\copyrightyear{2025}
\acmYear{2025}
\acmConference[ICVGIP 2025]{Indian Conference on Computer Vision, Graphics, and Image Processing}{December 17--20, 2025}{Mandi, India}
\acmBooktitle{Indian Conference on Computer Vision, Graphics, and Image Processing (ICVGIP 2025), December 17--20, 2025, Mandi, India}
\acmPrice{}
\acmDOI{10.1145/3774521.3774533}
\acmISBN{979-8-4007-1930-1/2025/12}

\begin{document}
\title{Label-Free Adaptation of Indic Printed OCR}

\author{Akash Manna}
\affiliation{%
\institution{IIIT Hyderabad}
\country{Hyderabad,India}
}
\author{Radha Krishna Deshpande}
\affiliation{%
\institution{IIIT Hyderabad}
\country{Hyderabad,India}
}
\author{Ajoy Mondal}
\affiliation{%
\institution{IIIT Hyderabad}
\country{Hyderabad,India}
}
\author{C.V. Jawahar}
\affiliation{%
\institution{IIIT Hyderabad}
\country{Hyderabad,India}
}

\renewcommand{\shortauthors}{Manna, et al.}

\begin{abstract}

Optical Character Recognition (OCR) for Indic scripts faces severe performance drops when models are deployed in domains with unseen fonts, degraded print quality, or complex background common in historical and low-resource archives. Annotating new data for each domain is costly and often impractical.

We present a label-free adaptation framework for Indic printed OCR requiring zero manual annotations. Our method uses an iterative semi-supervised training pipeline, starting from a pre-trained OCR model and refining it with high-confidence pseudo-labels from large unlabeled word-image corpora. A confidence-based selection mechanism filters noisy predictions, enabling effective domain adaptation even under heavy image degradation. Our adapted OCR demonstrates superior performance on degraded, historically significant documents featuring diverse printed fonts and multiple Indic languages. The proposed approach enables scalable and efficient OCR adaptation across varied domains and archive conditions by eliminating the need for manual annotations. It is particularly suited for large-scale digitization projects in multilingual, resource-constrained settings. All code and models will be publicly released to foster further research and real-world adoption.  

\end{abstract}

\ccsdesc[500]{Applied computing~Document analysis}
\ccsdesc[500]{Applied computing~Optical character recognition}

\keywords{Indic OCR, Semi-supervised Learning, Pseudo-labeling, Document Domain Adaptation, No-annotation, Word Recognition Rate}

\maketitle

\section{Introduction}

\begin{figure}[!ht]
\centerline{
\includegraphics[width=0.47\textwidth]{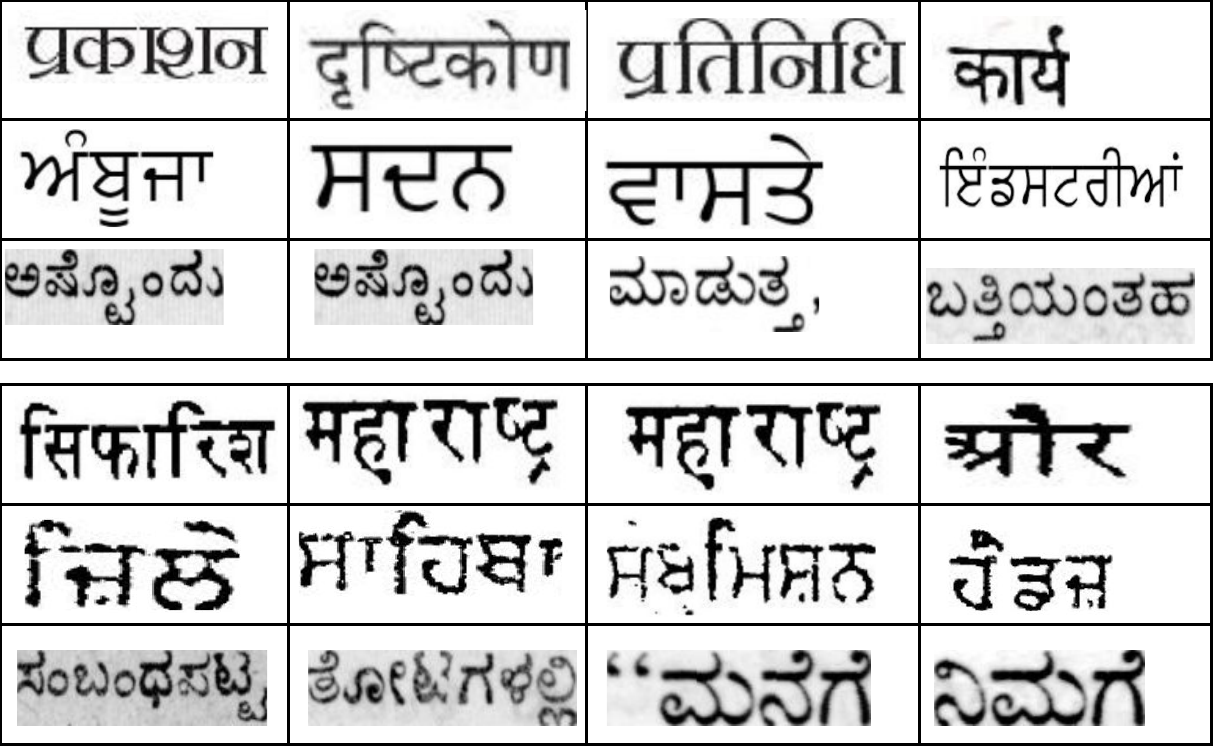}}
\vspace{-0.02\textwidth}
\caption{Top: Word images from the clean, annotated source dataset used to train the pretrained model. Bottom: Samples from the target dataset, containing degraded and visually challenging text instances.} \label{fig:dataset_fine-tuned_vs_pretrained}
\end{figure}

India has a long heritage of education and knowledge. Libraries and knowledge bases are a pivotal part of our culture. Indian digital open source libraries play a pivotal role in preserving and providing access to extensive collections of books, including many historical and culturally valuable texts.
National Digital Library of India (NDLI)~\cite{ndli2025}, Shodhganga digital repository~\cite{shodhganga}, and Parliament Digital Library~\cite{parliament_digital_library} have 35M books, 6M, 5M digital pages, respectively, over multiple languages and cultures. The quality of these documents greatly varies due to print quality, fonts, and physical degradation.
Optical Character Recognition (OCR) has long been a cornerstone of document analysis, evolving from traditional rule-based~\cite{156468} and statistical approaches~\cite{agazzi1993hidden} to advanced deep learning models~\cite{tesseract2021,li2023trocr}. An essential step in large-scale book digitization, such as digital libraries~\cite{swecha2025,dli2025,googlebooks2004,gutenberg}, is accurately recognizing printed text using OCR systems. However, the collection diversity, including books, manuscripts, and magazines, introduces various challenges.

The traditional supervised learning paradigm relies on curated annotations to achieve high performance~\cite{deng2009imagenet}, which is labour-intensive and often struggles out-of-domain. 

OCR systems trained on a single, clean dataset often struggle to generalize across style, background, font, print quality, leading to high recognition errors. While fine-tuning OCR models on specific target domains offers a potential solution, their effectiveness is constrained by the limited availability of labeled data and the high cost of manual annotation. It underscores the need for approaches that can adapt OCR models to new domains with minimal or no additional labeled data.

In order to make use of the unannotated data, semi-supervised approaches like pseudo-labeling have recently become popular, where proxy labels are generated for the unannotated images.~\citet{frinken2011co} showed that by utilizing the unlabeled data in addition to a fraction of the labeled data, they were able to boost the performance of an
existing handwriting recognition system on a new target dataset.

Inspired by previous works, to address the high cost and time requirements of manual data annotation, semi-supervised learning has emerged as a compelling alternative~\cite{gui2024survey}. Our framework uses high-confidence predictions from a pre-trained OCR model as pseudo-labels to iteratively adapt the model, eliminating the need for labeled target data. By exploiting large volumes of readily available unlabeled Indic document images --- sourced from repositories such as the Digital Library of India\footnote{\url{https://ndl.iitkgp.ac.in/}}, Lok Sabha records\footnote{\url{https://eparlib.nic.in/}} and State Assembly archives\footnote{\url{https://pvs.neva.gov.in/}} --- the method boosts recognition performance even in resource-scarce settings, without assuming significant domain shift.

Unlike traditional supervised methods that depend heavily on labeled data, our approach scales efficiently and provides a robust mechanism for adapting OCR models to new domains. Inspired by~\citet{wolf2018confidence}'s work, our method is built on the foundational assumption that high-confidence predictions approximate human-annotated labels well enough to guide effective learning without substantial domain shifts. Experimental results show consistent Word Recognition Rate (WRR) improvements across multiple Indic languages, including Hindi, Punjabi, and Kannada. These findings highlight the strength of the proposed adaptation strategy in enhancing pre-trained models with minimal supervision. 

The key contributions are summarized as follows:

\begin{itemize}   

\item \textbf{Label-free Adaptation Framework:} We introduce a semi-supervised training framework that adapts a pre-trained Indic OCR model to a new domain using only high-confidence pseudo-labels from the target dataset, requiring no additional manual annotations.

\item \textbf{Iterative Domain Adaptation at Scale:} Through iterative semi-supervised training, our method consistently improves Word Recognition Rate (WRR) by 4\% for Hindi, 5\% for Punjabi, and 5\% for Kannada on degraded and font-diverse printed collections, without relying on labeled target data.

\item \textbf{Multi-Lingual Adaptation:} We demonstrate the framework’s applicability across Indo-Aryan and Dravidian language families, evidencing robust linguistic generalization for diverse Indic scripts.

\end{itemize}

\section{Related Work}

\paragraph{\textbf{Deep Learning in Text Recognition:}}

Early methods of printed document recognition heavily relied on sequential classifiers, such as Hidden Markov Models (HMMs)~\cite{eddy1996hidden} and graphical models like Conditional Random Fields (CRFs)~\cite{sutton2012introduction}. These models process entire line images without the need for explicit segmentation into words or characters. However, their limited ability to capture long-range dependencies in text sequences was a significant challenge.

To address the challenges in sequence modeling for both printed and handwritten text recognition, Long Short-Term Memory (LSTM) networks have become the standard approach due to their ability to retain information over longer periods. Notably, the work of Graves \emph{et al.}~\cite{graves2008offline} was among the first to demonstrate the effectiveness of LSTMs in recognizing handwritten text. These architectures are adapted to handle printed text across various scripts and languages~\cite{10.1145/2505377.2505394,binunya2025multilingual}.

The rise of deep learning further revolutionized the field, particularly through using Convolutional Neural Networks (CNNs) for visual feature extraction. Recent studies have shown that CNN-based feature extractors achieve state-of-the-art performance on various scene text datasets~\cite{10.1007/978-3-031-18913-5_23}.

Building on these advancements, Convolutional Recurrent Neural Networks (CRNNs) are introduced, combining CNNs for spatial encoding with Recurrent Neural Networks (RNNs) for sequence modeling. CRNNs have demonstrated superior performance to traditional bidirectional LSTM (BLSTM) networks in printed document recognition tasks~\cite{li2017scene,zhang2019character}.

More recently, attention-based encoder-decoder architectures have gained prominence for character sequence prediction. These models allow dynamic focus on different regions of the input image during decoding, significantly improving robustness and recognition accuracy, particularly in complex and cluttered text scenarios~\cite{vaswani2017attention, lee2016recursive,yang2017learning}.

\begin{figure*}[!t]
\centerline{
\includegraphics[width=0.98\textwidth]{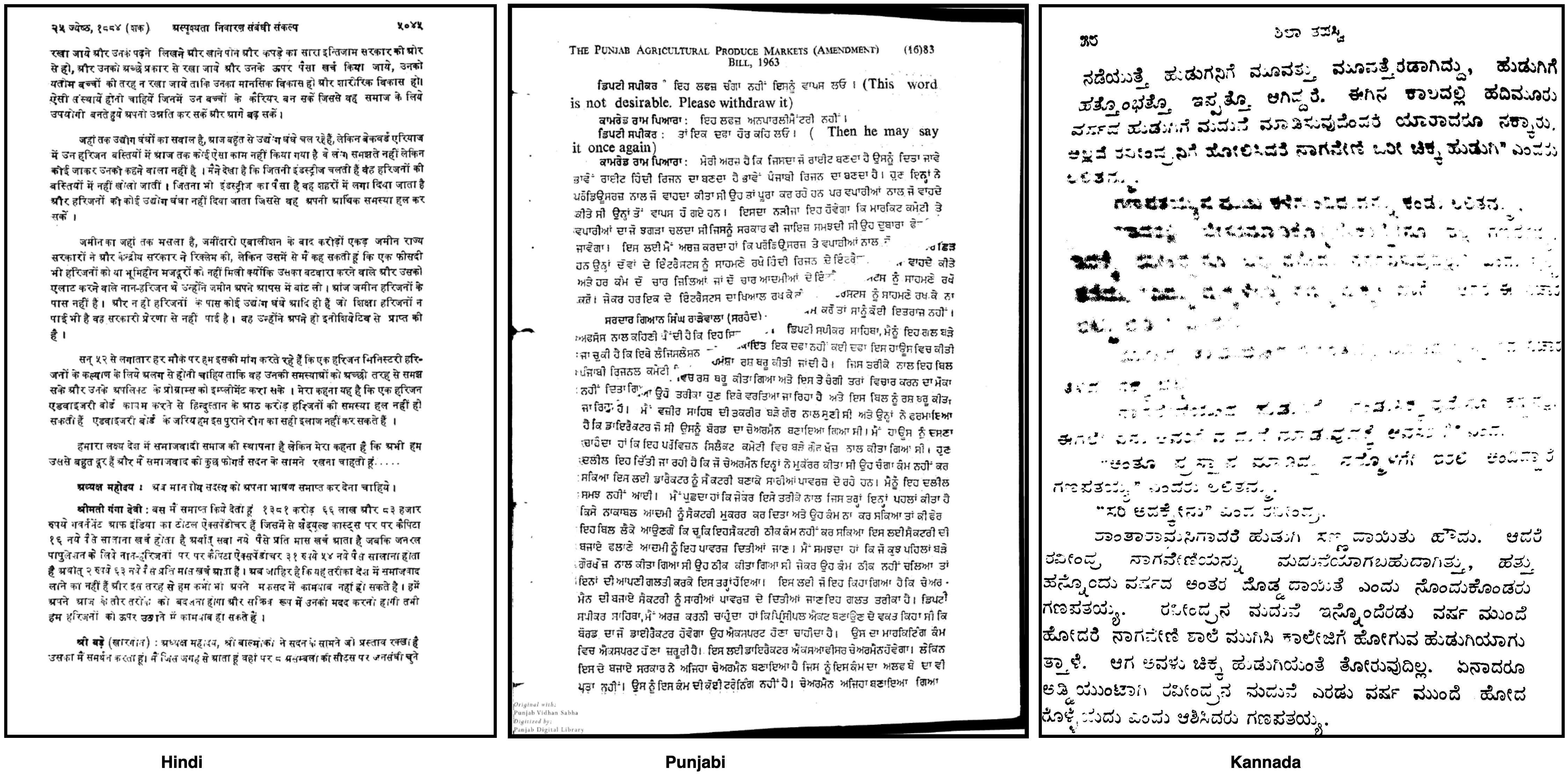}}
\vspace{-0.02\textwidth}
\caption{Hindi, Punjabi, and Kannada samples from the target dataset, illustrating degraded print quality typical of old, low-resolution documents.}\label{fig:placeholder}
\end{figure*}

\paragraph{\textbf{Learning with Limited Supervision:}} 
Due to the high computational cost of training DNNs from scratch, it is now standard practice to pre-train models on large-scale generic datasets and then fine-tune them on domain-specific data. For example, OCR models have been adapted by pre-training on ImageNet and later fine-tuning on historical documents~\cite{yang2017learning}. However, the gains in character recognition were often marginal due to the significant domain mismatch --- ImageNet’s natural images differ greatly from document images in terms of degradation, font, and layout characteristics.

While fine-tuning can yield improvements, it still requires a non-trivial amount of annotated data and does not fully exploit the abundance of unlabeled data that is often available. This limitation has motivated interest in semi-supervised learning, which leverages labeled and unlabeled data. Techniques like pseudo-labeling where high-confidence predictions on unlabeled images are treated as training targets have proven effective across tasks, including handwriting recognition. Studies have shown that combining a small labeled subset with unlabeled data can yield performance comparable to fully supervised models~\cite{li2019towards,xie2020self}, demonstrating the potential of SSL to reduce annotation burdens while maintaining generalization~\cite{qu2024boosting,kiss2024self}.

In recent developments pertinent to our work, ~\cite{wolf2024self} utilises AttributeCNN~\cite{abdulnabi2015multi} with available lexicon for word spotting and a self-supervised recognition with binary cross-entropy for English Handwritten documents. Unlike prior work, our method focuses on improving word-level recognition performance using a CRNN-based algorithm~\cite{shi2016end} with CTC loss by incorporating large-scale unlabeled dataset from Indic Scripts. By integrating finetuning with an annealing confidence-driven self-training loop, our method demonstrates robust adaptation and improved recognition accuracy in low-annotation settings.
It establishes our work as a step forward in developing scalable, annotation-efficient OCR systems adaptable to diverse linguistic settings.
\paragraph{\textbf{Emergence of Large Dataset:}}
Recent advancements in deep learning attract large data collections~\cite{Alkhudhayr2024Deep}. There are publicly available libraries~\cite{openlibrary,doab}, repositories~\cite{internetarchive,hathitrust,gutenberg} that provide free access to millions of books and journals. Digital libraries, repositories, and archives provide massive page-level collections. \citet{garris1997impact} argues that the quality of these collections varies significantly due to scanning quality, physical damage, and non-homogeneity of fonts. It challenges traditional Deep Learning paradigms, as the domain gap between clean training data and degraded real-world documents leads to poor generalization and unreliable performance. Unlocking the potential of this data necessitates sophisticated pre-processing and applying techniques like self-supervised and semi-supervised learning.

\section{Dataset}

\begin{figure}[!ht]
\centerline{
\includegraphics[width=0.48\textwidth]{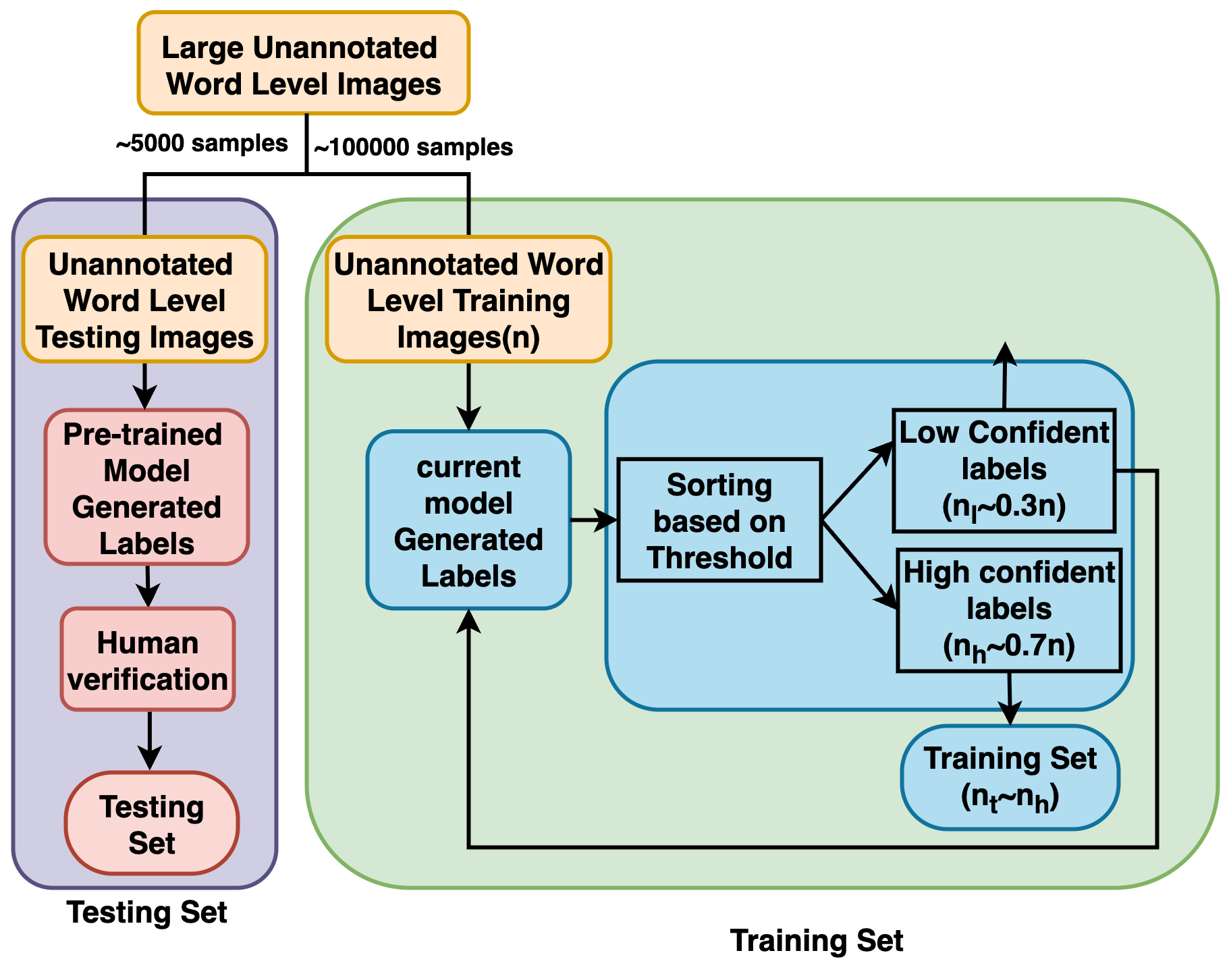}}
\vspace{-0.02\textwidth}
\caption{Annotation workflow with visual verification, where language experts separate correct predictions from incorrect ones.}\label{fig:annotation_process}
\end{figure}

\subsection{Training and Seed Datasets}

The training dataset consists of two subsets. \textit{Collection-1} is a smaller set containing manually annotated word-level images used to train the existing pre-trained model. \textit{Collection-2} is a large, carefully curated collection of unannotated word-level images. Representative word-level and page-level samples from these subsets are shown in Figure~\ref{fig:dataset_fine-tuned_vs_pretrained} and~\ref{fig:placeholder}, respectively.
A non-zero Kullback-Leibler (KL) divergence between \textit{collection-1} and \textit{collection-2}, evaluated across both training and testing datasets with respect to the seed dataset, indicates that the long-tail distribution is effectively maintained throughout the process.

The controlled annotated word-level images play a crucial role in establishing a strong supervisory signal, especially during the initial phases of model training. A defining feature of this seed dataset is its intentional selection from a data distribution that doesn't differs from the one used to train the original pre-trained model (\textit{Collection-1}). This strategic choice is essential for rigorously assessing the model’s robustness to domain shifts and ability to adapt to new data contexts.

\subsection{Test Datasets}
We curated a new, high-quality test set for each language to assess the model’s generalization ability on the data distribution represented by \textit{Collection-3}. The process began by selecting over 5,000, 7,681, and 7,086 candidate samples from \textit{Collection-2} of Hindi, Punjabi, and Kannada, respectively, which were initially evaluated using zero-shot inference from the pre-trained model. These predictions, along with the corresponding image samples, underwent meticulous human verification and annotation to ensure the accuracy and reliability of the final test set.

\begin{table}[!ht]
\begin{center}
\resizebox{\columnwidth}{!}{%
\begin{tabular}{|l|l|l|l|l|r|}\hline
\textbf{Collection} &\textbf{Language} &\textbf{Source} &\textbf{Ann.} &\textbf{Purpose} &\textbf{\#Words} \\\hline
\multirow{3}{*}{\textit{Collection-1}}
&Hindi &Lok Sabha      &Yes &Seed Training &3,000 \\
&Punjabi &Vidhan Sabha &Yes &Seed Training &5,000 \\
&Kannada &NDLI        &Yes &Seed Training &3,000 \\\hline
  
\multirow{3}{*}{\textit{Collection-2}}
& Hindi & Lok Sabha & No  & Training &1,30,574 \\
& Punjabi & Vidhan Sabha & No  & Training &1,00,636 \\
& Kannada & NDLI & No  & Training &80,566 \\\hline  

\multirow{3}{*}{\textit{Collection-3}}
& Hindi & Lok Sabha & Yes & Testing &5,000 \\
& Punjabi & Vidhan Sabha & Yes & Testing &7,681 \\
& Kannada & NDLI & Yes & Testing &7,086 \\\hline
\end{tabular}%
}
\end{center}
\caption{Statistics of the labeled seed training set, unlabeled training set, and labeled test set for Hindi, Punjabi, and Kannada. \textit{Collection-1} is a small, manually annotated dataset used for initial training. \textit{Collection-2} is a large, unannotated dataset used for semi-supervised training. \textit{Collection-3} serves as the evaluation set and is manually annotated, sampled from the same distribution as \textit{Collection-2} to assess domain-specific generalization.}\label{tab:collection_stats}
\end{table}

\subsection{Data Curation and Annotation}

The \textbf{Hindi} dataset was sourced from Lok Sabha parliamentary proceedings~\cite{pdl_india} from 1960 to 1970. For \textbf{Punjabi}, historical legislative records from the 1963 Punjab Vidhan Sabha~\cite{pvs_neva} proceedings were utilized. The \textbf{Kannada} dataset was curated from a diverse collection of historical documents (1900–2000) available through the Digital Library of India (DLI)~\cite{ndli2025}. Word-level images were automatically extracted using Tesseract~\cite{smith2007overview}, resulting in unannotated training sets comprising approximately 130,574, 100,636, and 80,566 word-level images for Hindi, Punjabi, and Kannada, respectively.

For evaluation, test sets containing 5,000 (Hindi), 7,681 (Punjabi), and 7,086 (Kannada) word-level images were curated from the same respective distributions. Text predictions for these samples were initially generated using a pre-trained OCR model and subsequently verified and corrected through a human-in-the-loop process to construct high-quality, manually annotated validation sets. Fig.~\ref{fig:annotation_process} illustrates the pipeline for training and test set creation.

\subsection{Dataset Statistics:}
\begin{figure}[!ht]
\centerline{
\includegraphics[width=0.48\textwidth]{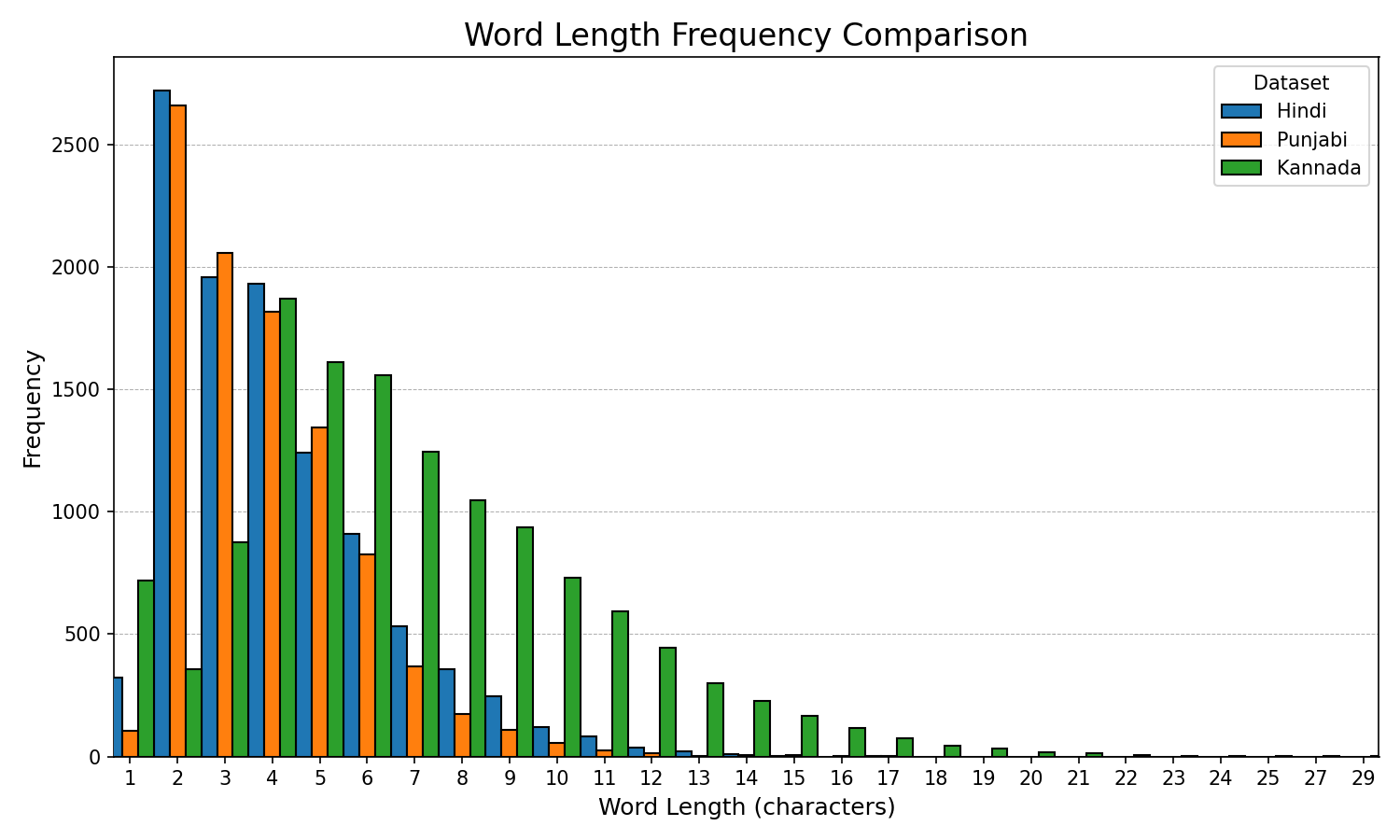}}
\vspace{-0.02\textwidth}
\caption{Word length distribution for Hindi, Punjabi and Kannada datasets. Word lengths range primarily from 2 to 7 characters, with average values appearing fractional due to mean aggregation.}\label{fig:Word_length_distribution}
\end{figure}

Table~\ref{tab:collection_stats} provides language-wise statistics for \textit{Collection-1}, \textit{Collection-2}, and \textit{Collection-3}. Fig.~\ref{fig:Word_length_distribution} illustrates the word length distribution for Hindi, Punjabi, and Kannada. The data reveals a right-skewed distribution, with shorter words being more frequent. Most words fall within the 2–7 character range, with a mode around 3 for both languages. Words exceeding 10 characters are rare, and their frequency declines sharply as length increases for Hindi and Punjabi. Kannada has a larger number of long words than other languages.

Aula \emph{et al.}~\cite{aula2021improvement} highlight that fading, broken characters, and noise are among the most common defects in historical documents. These issues often stem from physical and environmental factors that degrade image quality over time. For instance, abrasion (i.e., fading) can lead to incomplete glyphs, while bleed-through introduces unwanted background artifacts that interfere with OCR~\cite{sun2016blind}. Cockling, or the wrinkling of paper due to humidity, further distorts word shapes. Additionally, quality-related noise~\cite{ganbold2015history} includes stains, uneven illumination, shadows, spots, and colored backgrounds --- typically resulting from aging, physical damage, or suboptimal scanning conditions. Abrasion is identified by detecting regions with low edge density in text areas, wrinkling is characterized by measuring local curvature in intensity patterns, and noise is estimated using a high-pass filter variance to capture background distortions. As illustrated in Fig.~\ref{fig:placeholder}, samples often exhibit multiple overlapping defects, highlighting the complexity of degradation in real-world historical scans, as expected in historical documents.
\section{Methodology}

\subsection{Pre-trained Model}

\begin{figure}[!ht]
\centerline{
\includegraphics[width=0.48\textwidth]{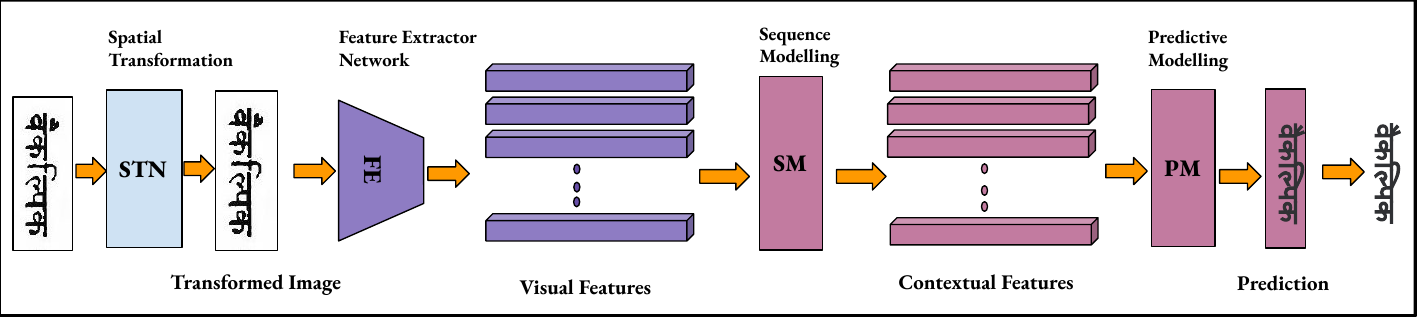}}
\vspace{-0.02\textwidth}
\caption{Illustrates architecture of pre-trained model. }\label{fig:pretrained_model}
\end{figure}

The pre-trained model as shown in Fig.~\ref{fig:pretrained_model} is trained on Mozhi dataset~\cite{mathew2025towards}.

The CRNN model~\cite{shi2016end} excels at recognizing variable-length text by combining CNN-based feature extraction, RNN-based sequence modeling, and CTC~\cite{graves2006connectionist} transcription in an end-to-end architecture. This design removes the need for costly character-level segmentation, making it well-suited for large-scale datasets. CNNs extract sequential features from the input image, RNNs capture contextual dependencies, and CTC decodes the sequence by collapsing repetitions and removing blanks, enabling accurate transcription without page-level labels.

\begin{figure}[!ht]
\centerline{
\includegraphics[width=0.48\textwidth]{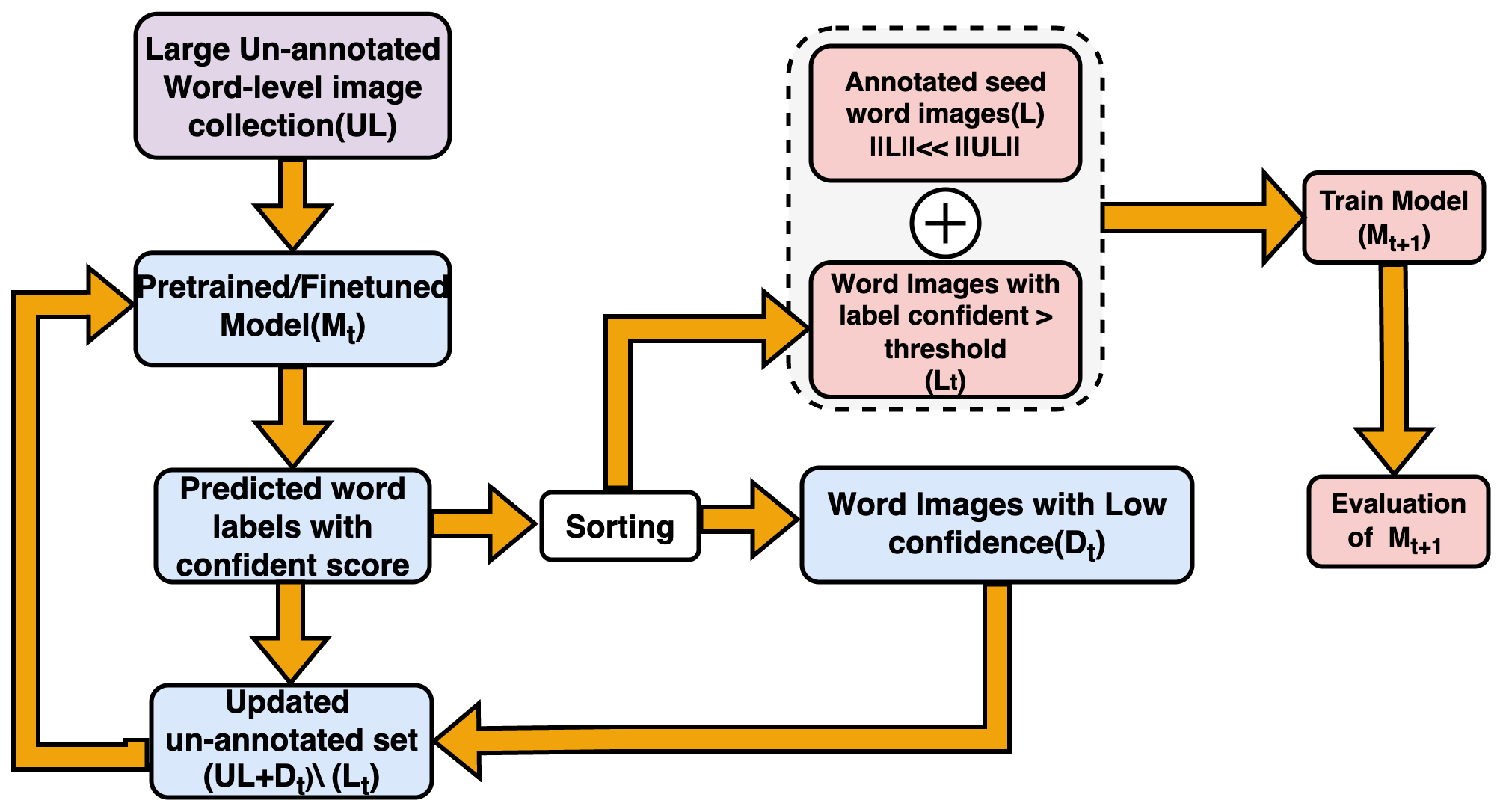}}
\vspace{-0.02\textwidth}
\caption{Overview of the proposed pipeline for semi-supervised training for adapting existing Indic OCR. The model iteratively refines itself using high-confidence pseudo-labels until convergence --- either when performance saturates or the number of confidently predicted samples declines.}\label{fig:method_overview}
\end{figure}

Our proposed pipeline (see Fig.~\ref{fig:method_overview}) adopts a semi-supervised learning framework to boost word-level recognition performance, especially in low-resource settings with limited annotated data. Built on the semi-supervised training paradigm, the model iteratively refines itself by generating high-confidence pseudo-labels from unlabeled samples. These pseudo-labeled examples are then incorporated into the training pool, enabling the model to learn from a much larger dataset than manual annotation alone would allow~\cite{kivsvs2024self}.

\begin{algorithm}[!ht]
\SetAlgoLined
\KwIn{
$U$: Unlabeled data pool \\
$L_0$: Initial labeled seed set \\
$D_{val}$: Held-out validation set \\
$M_0$: Initial model \\
$\tau_0$: Initial confidence threshold \\
$k_{max}$: Max iterations \\
$n$: Early stopping patience
}
\KwOut{
$M^*$: The optimal model
}
\BlankLine
\textbf{Initialize:} \\
$L \leftarrow L_0$; \quad $M^* \leftarrow M_0$; \quad $p \leftarrow 0$ \\
$A^* \leftarrow \text{Acc}(M_0, D_{val})$; \quad $\tau \leftarrow \tau_0$ \\
\BlankLine
\For{$k \in \{1, \dots, k_{max}\}$}{
\tcp{Generate pseudo-labels with current confidence $\tau$}
$L' \leftarrow \{ (x, \hat{y}) \mid x \in U, (\hat{y}, c) = M^*(x), c \ge \tau \}$ \\

\If{$L' = \emptyset$ \textbf{or} $p \ge n$}{\textbf{break}}

\tcp{Augment data, fine-tune, and evaluate}
$L \leftarrow L \cup L'$; \quad $U \leftarrow U \setminus \{x \mid (x, \_) \in L'\}$ \\
$M' \leftarrow \text{FineTune}(M_0, L)$ \\
$A' \leftarrow \text{Acc}(M', D_{val})$ \\

\tcp{Update best model based on validation accuracy}
\If{$A' > A^*$}{
$A^* \leftarrow A'$; \quad $M^* \leftarrow M'$; \quad $p \leftarrow 0$ \\
} \Else{
$p \leftarrow p + 1$ \\
}

\If{$k \pmod{10} = 0$}{
$\tau \leftarrow \tau \times 0.95$ \tcp*{Anneal threshold every 10 iterations}
}
}
\BlankLine
\Return $M^*$
\caption{Iterative Semi-supervised Training with Dynamic Confidence Threshold.}
\label{alg:self_training_dynamic}
\end{algorithm}

\subsection{Initialization and Pseudo-Label Generation}

Given a large unannotated corpus of word-level images $D$, we first pass each sample through a pre-trained model $\theta_{0}$. This results in a pseudo-labeled dataset $D^* = \{(I_{1}, y_{1}^*),(I_{2}, y_{2}^*),...(I_{n}, y_{n}^*)  \}$, where $y_i^*$ represents the pseudo-label (predicted transcription) of word-level image $I_i$. Each prediction is associated with a confidence score. To distinguish reliable predictions, we apply a confidence-based threshold $\tau \in [0,1]$ and partition the dataset $D^*$ into two disjoint subsets:

\begin{equation}
\exists D_{h}, D_{l} \subseteq D \text{ such that } D_{h} \cap D_{l} = \emptyset, \quad D_{h} \cup D_{l} = D^*,
\label{eq:no_split}
\end{equation}
\begin{align}
D_{\text{h}} &= \{ I_{i} \in D \mid \theta_{0}(x) \geq \tau ; i\in[1, p]\} \\
D_{\text{l}} &= \{ I \in D \mid \theta_{0}(x) < \tau; i\in [p+1, n] \}.
\end{align}

Here, $D_{h}$ contains the high-confidence pseudo-labeled samples used for further semi-supervised training, while $D_{l}$ holds lower-confidence predictions that are excluded to maintain label quality.

\begin{figure*}[!t]
\centerline{
\includegraphics[width=0.98\textwidth]{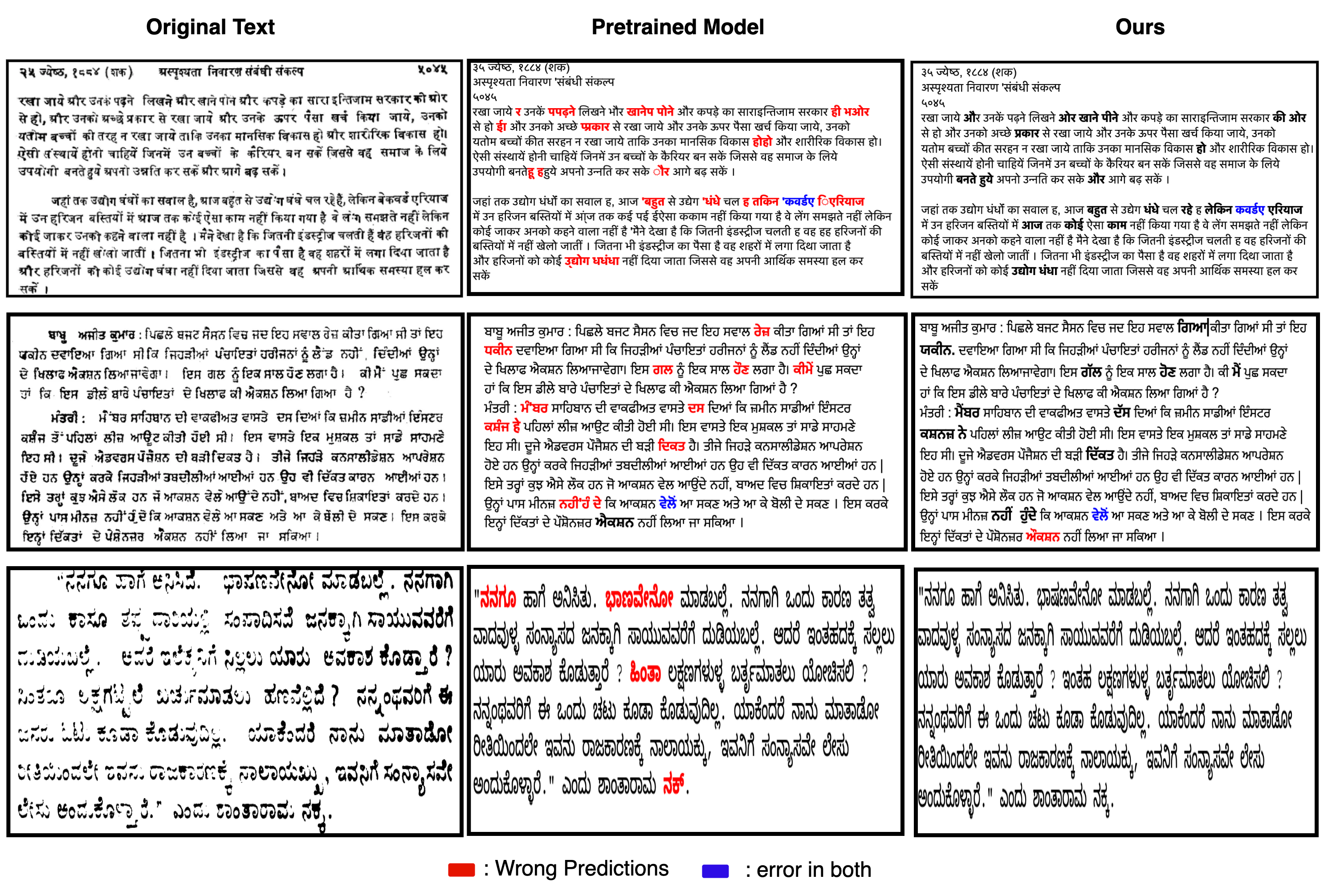}}
\vspace{-0.02\textwidth}
\caption{Recognition results on Hindi (top, Parliament), Punjabi (middle, Punjab Vidhan Sabha), and Kannada (bottom, NDLI) test samples. The pre-trained OCR struggles across all languages, while our adapted model delivers markedly improved accuracy.}\label{fig:hindi_pre_vs_SS}
\end{figure*}

\subsection{Choice of threshold ($\tau$)}

In semi-supervised learning, selecting an appropriate confidence threshold for pseudo-labeling is crucial. For each unlabeled sample in $U$, we estimate the network’s confidence $e$ by computing the log probability distribution from model $M_i$ over the $C$ character classes in our vocabulary, as shown in Eq.~\ref{eq:score}, where $p_i$ denotes the RNN’s predicted probability at each time step $t$.

\begin{equation}\label{eq:score}
    \text{Confidence} = -\sum_{i=1}^{t} \log(p_i)
\end{equation}

A fixed confidence threshold can restrict sample selection early on and cause confirmation bias later. In contrast, fully adaptive thresholds risk introducing low-quality pseudo-labels, especially for challenging or minority classes. To address this, we use a hybrid strategy—starting with a 0.95 threshold, then lowering it by 5\% every 10 epochs to a minimum of 0.5. This schedule enables the model to learn from reliable samples first, then gradually expand to harder cases, which is crucial when adapting between significantly different source and target datasets~\cite{mathew2025towards}.



\subsection{Iterative Learning}

Algorithm~\ref{alg:self_training_dynamic} outlines the steps of our semi-supervised training pipeline for Indic OCR. Starting with a pre-trained model $\theta_0$, we initialize training using a set of $p$ high-confidence pseudo-labeled samples from the unlabeled dataset $D_0$. It yields an updated model $\theta_1$, which is then used to infer pseudo-labels for the remaining $n - p$ samples in the low-confidence set $D_l$. Based on the confidence scores of these new predictions, the samples are split again into $D^1_h$ and $D^1_l$, where $D^1_h$ contains the new high-confidence samples. These are aggregated with the existing $D_h$ set, increasing the training pool size to $p + m$, and used to train the next model iteration $\theta_2$.
This iterative process continues, generating successive model checkpoints $\theta_{i+1}$ from $\theta_i$, until one of the following termination conditions is met: (i) all unlabeled samples have been confidently pseudo-labeled, i.e., $D^i_l = \emptyset$ and $D^i_h = D$, or
 (ii) no further performance gains are observed on a held-out evaluation set, indicating convergence.
 
Since the labeled seed dataset $L$ and the unlabeled corpus $D$ originate from different distributions (i.e., with a non-zero KL divergence), the model is susceptible to confirmation bias --- a common issue in semi-supervised training, especially under domain shift. To mitigate this, we incorporate language-specific $L$, ensuring the reliability of supervision, specially, crucial during initial phase of training. This enables effective utilization of large-scale unlabeled data, making our approach particularly suitable for low-resource Indic scripts where manual annotation is costly and labor-intensive.

\section{Experiments and Result Analysis}

\paragraph{\textbf{Experimental Setup:}}

All experiments were conducted on a single NVIDIA GeForce RTX 4060 GPU with 16GB of VRAM. Each model was trained for 200 epochs with all parameters unfrozen to enable full backpropagation. We initialized weights using a pre-trained model of the same language. Optimization was performed using the AdaDelta algorithm~\cite{Zeiler2012ADADELTAAA}, with a relatively high initial learning rate (e.g., 0.8–1.0) to encourage aggressive exploration of the loss landscape and accelerate convergence. This strategy was designed to combine the advantages of pre-training with effective task-specific adaptation. The training process tool ~10 hours for each experiment.

\paragraph{\textbf{Data Augmentation:}}

We apply standard data augmentation techniques during training to improve the model’s robustness and generalization. These include random affine transformations such as rotation, translation, shearing, and cropping, as well as photometric distortions like adjustments to brightness, contrast, saturation, and hue. The augmentation parameters are carefully tuned to simulate the variability commonly observed in historical document images while minimizing the risk of overfitting.

\paragraph{\textbf{Evaluation Metrices:}}

We use popular metrics Character Recognition Rate (CRR) and Word Recognition Rate (WRR) to evaluate the models' performance. 

\begin{equation*}
CRR = \frac{T_{c}}{N_{c}}\ \text{and}\ WRR = \frac{T_{w}}{N_{w}},   
\end{equation*}
where $T_c$ and $T_w$ are correctly predicted the number of characters and words, respectively, and $N_c$ and $N_w$ are the number of characters and words, respectively, in the ground truths.
\subsection{Comparison With Other OCRs}

\begin{table}[!ht]
\begin{center}
\resizebox{\columnwidth}{!}{%
\begin{tabular}{|l|*{5}{r|}}\hline
\textbf{Language} & \multicolumn{5}{c|}{\textbf{WRR \%}} \\
\cline{2-6}
& \textbf{EasyOCR} & \textbf{Tesseract} & \textbf{Qwen2.5VL} & \textbf{Pre-trained} & \textbf{Our} \\
\hline
Hindi   & 51.78 & 42.10 & 47 & 87.27 & \textbf{92.13} \\
\hline
Punjabi & –  & 4.78 & 0.37 & 75.15 & \textbf{77.20} \\
\hline
Kannada & 30.23 & 19.15 & 0.62 & 88.78 & \textbf{93.19} \\
\hline
\end{tabular}%
}
\end{center}
\caption{Performance comparison (WRR \%) of our adapted OCR against EasyOCR, Qwen2.5VL and Tesseract across Hindi, Punjabi, and Kannada. EasyOCR does not support Punjabi.}\label{tab:wrr_comparison_modified}
\end{table}

\begin{figure}[!ht]
\centerline{
\includegraphics[width=0.48\textwidth]{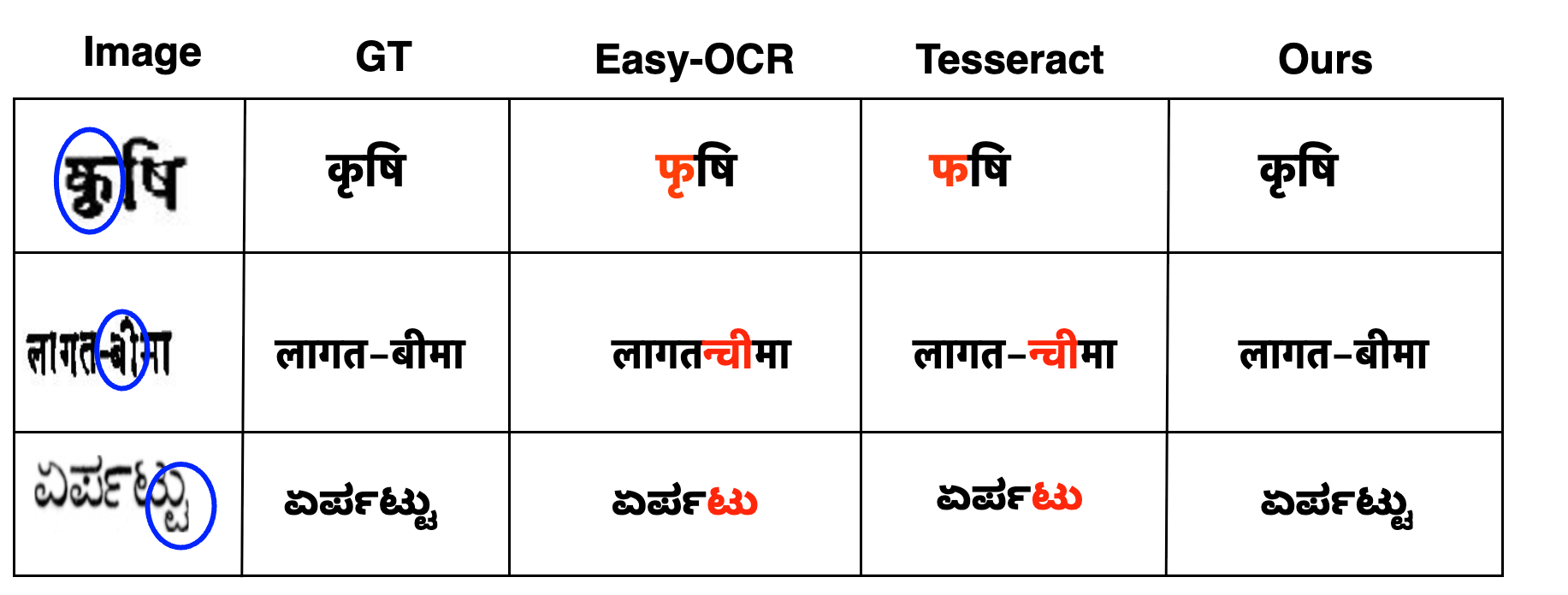}}
\vspace{-0.02\textwidth}
\caption{Examples from Hindi and Kannada texts where both EasyOCR and Tesseract struggle to recognize characters degraded by poor print quality.}\label{fig:hindi_kannada_easyocr}
\end{figure}

Table~\ref{tab:wrr_comparison_modified} provides a detailed performance comparison of our adapted OCR, against three widely used OCR systems: EasyOCR~\cite{Kittinaradorn2024EasyOCR}, Tesseract~\cite{tesseract2021}, and pre-trained model~\cite{mathew2025towards}. The comparison is based on Word Recognition Rate (WRR\%) across documents in three Indic languages: Hindi, Punjabi, and Kannada. The results indicate that our adapted OCR performs well across all evaluated languages. In \textbf{Hindi}, our model attains a WRR of 92\%, surpassing EasyOCR (52\%), Tesseract (42\%), and the pre-trained (87\%). For \textbf{Kannada}, which is often considered a challenging script for OCR systems, our OCR achieves 93\%, outperforming EasyOCR (30\%), Tesseract (19\%), and the pre-trained model (89\%) by significant margins. Notably, in \textbf{Punjabi}, EasyOCR does not provide support, while our OCR still outperforms Tesseract (5\%) and the pre-trained model (75\%) with a WRR of 77\%. These results highlight the robustness and adaptability of our adapted OCR, particularly in low-resource and under-supported languages. The consistent improvements across languages demonstrate the effectiveness of our semi-supervised learning approach, which enables better generalization and fine-grained recognition compared to traditional and pre-trained systems. 
As shown in Fig.~\ref{fig:hindi_kannada_easyocr}, our model effectively adapts to words with degraded print quality, whereas existing OCR systems struggle. EasyOCR and Tesseract, in particular, are trained primarily on relatively clean images, limiting their performance in such challenging scenarios. Our model has adopted to these set without any human annotations

\paragraph{\textbf{Qualitative Analysis:}}

\begin{figure}[!ht]
\centerline{
\includegraphics[width=1\linewidth]{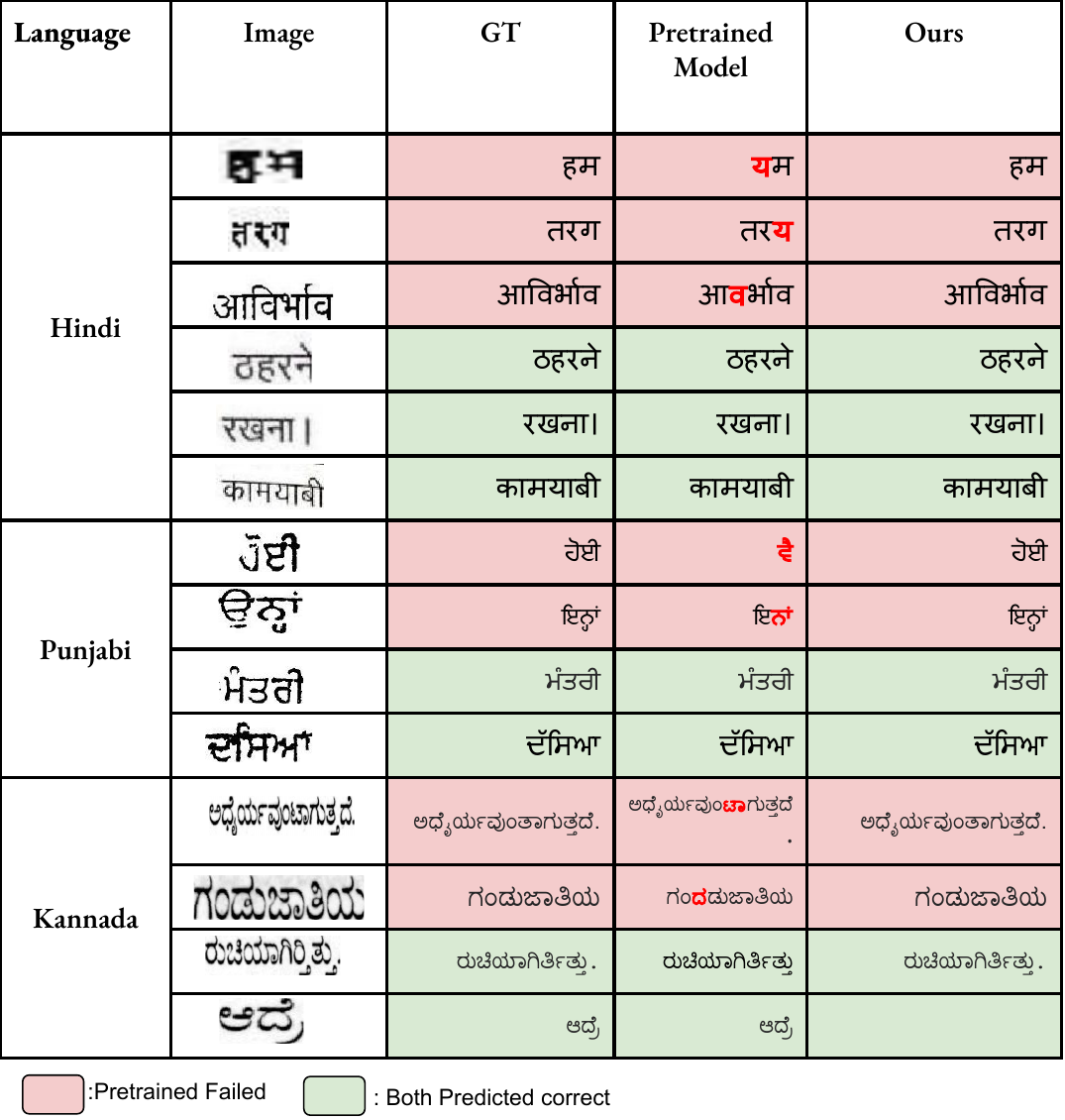}}
\vspace{-0.02\textwidth}
\caption{Representative qualitative results from the test set for Hindi, Punjabi, and Kannada, with erroneous characters highlighted in red.} \label{fig:qualitative_analysis}
\end{figure}

While our pre-trained models are primarily exposed to clean, high-quality training data, their performance does not fully generalize to real-world scenarios containing degraded or noisy text. We observe a noticeable drop in recognition accuracy when evaluated on the target dataset, including various document defects and natural handwriting variations. This performance deterioration is particularly evident at the character level, where the model often fails to accurately recognize isolated or distorted characters.
As illustrated in Figs.~\ref{fig:hindi_pre_vs_SS} and~\ref{fig:qualitative_analysis}, this issue persists across all three evaluated languages: Hindi, Punjabi, and Kannada. The model struggles with inconsistently shaped characters, blurred strokes, and non-uniform spacing factors commonly present in handwritten or scanned documents. These observations highlight a critical limitation of relying solely on clean, synthetic, or high-quality data for pretraining. 

\subsection{Ablation Study}

\paragraph{\textbf{Impact of Unlabeled Data Volume on Performance:}}

\begin{table}[!ht]
\begin{center}
\begin{tabular}{|r|r|}
\hline
No. training sample & WRR(\%)\\
\hline
10 & 88.89 \\
\hline
1,000 & 89.11\% \\
\hline
100,000 & 92.25\% \\
\hline
$\ge$ 100,000 & $\approx$ 93\% \\
\hline
\end{tabular}
\end{center}
\caption{Shows the impact of increasing unlabeled training samples on recognition performance (WRR\%) in a semi-supervised setting on Hindi collection. With small number of samples it performs same as its pretrained model.}\label{tab:ablation_data_vs_performce}
\end{table}

We conducted an ablation study to assess the impact of varying the volume of unlabeled training samples on recognition performance. As shown in Table ~\ref{tab:ablation_data_vs_performce}, the Word Recognition Rate (WRR\%) improves consistently by including more unannotated data during training. Starting with just 10 unlabeled samples, the model achieves a WRR of 88\%. It increases to 89\% with 1,000 samples and rises to 92\% when 10,000 samples are used. Notably, the performance appears to plateau beyond this point, with additional samples ($\ge$10,000) offering marginal or no improvement.

This trend confirms our underlying hypothesis that incorporating larger volumes of unlabeled data enhances recognition accuracy, particularly in a semi-supervised setting. It also highlights the model’s ability to learn meaningful representations from unlabeled data, even when ground-truth annotations are scarce. However, the diminishing performance gains beyond a certain threshold suggest a saturation point, beyond which additional unlabeled data yields limited benefit.

\paragraph{\textbf{Impact of Initial Pre-trained Model:}}

\begin{table}[!ht]
\begin{center}
\begin{tabular}{|l|c|}
\hline
\multicolumn{1}{|c|}{Method} & \multicolumn{1}{c|}{WRR(\%)} \\
\hline
Random Initialization & 6.01\\
\hline
Pre-trained with other language (Punjabi) & 51.93\\
\hline
Pre-trained with same language (Hindi) & 92.35\\
\hline
\end{tabular}
\end{center}
\caption{Shows impact of different initialization and pre-training strategies to improve accuracy in a semi-supervised settings.}
\label{tab:pretraining_ablation}
\end{table}

We evaluated three initialization strategies for OCR: random initialization, cross-lingual pretraining, and language-specific pretraining. As shown in Table~\ref{tab:pretraining_ablation}, training from scratch yielded only 6\% WRR, while initializing with Punjabi-pretrained weights improved performance to 51\%, confirming the benefits of cross-lingual transfer. The highest score, 92\% WRR, came from Hindi-pretrained weights, demonstrating the decisive advantage of language-specific pretraining through better alignment in script, vocabulary, and character patterns. These results highlight pretraining as a critical factor for efficient fine-tuning and robust OCR performance in low-resource settings. However, algorithm~\ref{alg:self_training_dynamic} is unable to leverage the benefits of initialization through cross-lingual pretraining.

\subsection{Effectiveness of Our Adapted OCR}

\begin{figure}[!ht]
\centerline{
\includegraphics[width=0.48\textwidth]{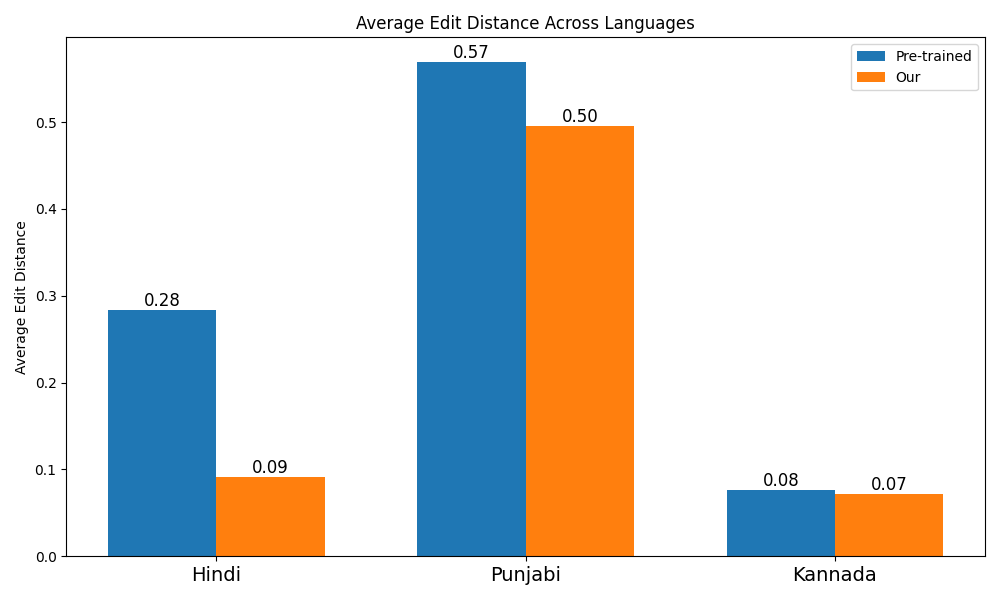}}
\vspace{-0.02\textwidth}
\caption{Average edit distance comparison between the pre-trained OCR and our adapted OCR, showing consistently lower errors across all languages in our adapted model.} \label{fig:average_edit_distance}
\end{figure}

Our adapted OCR reduces the severity of edit distances of predicted words compared to GT. As shown in Fig.~\ref{fig:average_edit_distance}, with $\geq 2$ edit distance, our method performs well in all the languages. Errors with an edit distance of $= 1$ are more prominent than those from pretrained models. However, errors are less common with an edit distance of $\geq 2$. It implies a shift of errors from more severe to less severe. The Fig.~\ref{fig:average_edit_distance} supports this observation.

\section{Conclusion:}

This paper addresses the challenge of data scarcity in Indic OCR by introducing an iterative semi-supervised training pipeline that harnesses large, unannotated, out-of-domain document collections. Unlike conventional methods, our approach enhances pre-trained models by scaling the use of unlabeled data, yielding specialised OCR systems that outperform general-purpose baselines without additional manual annotation. In this work, we didn't analyse the performance saturating factors for performance, scaling laws for models, datasets and the optimal conditions in detail.
While results may vary with unlabeled data quality, the method shows strong potential, with future work to extend it to other complex scripts and low-resource languages.


\begin{acks}
    This work is supported by MeitY, Government of India, through
the NLTM-Bhashini project.
\end{acks}

\bibliographystyle{ACM-Reference-Format}
\bibliography{reffs}

@inproceedings{kivsvs2024self,
  title={Self-supervised Pre-training of Text Recognizers},
  author={Ki{\v{s}}{\v{s}}, Martin and Hradi{\v{s}}, Michal},
  booktitle={International Conference on Document Analysis and Recognition},
  pages={218--235},
  year={2024},
  organization={Springer}
}

@misc{dli2025,
  title        = {Digital Library of India},
  howpublished = {\url{http://www.dli.gov.in/}},
  year         = {2025},
  note         = {Accessed: June 25, 2025}
}

@inproceedings{graves2006connectionist,
  title = {Connectionist temporal classification: labelling unsegmented sequence data with recurrent neural networks},
  author = {Graves et. al},
  booktitle = {Proceedings of the 23rd International Conference on Machine Learning (ICML)},
  pages = {369--376},
  year = {2006},
  organization = {Association for Computing Machinery},
  address = {Pittsburgh, PA, USA},
  url = {https://www.cs.toronto.edu/~graves/icml_2006.pdf}
}

@misc{tesseract2021,
  author       = {Stefan Weil and others},
  title        = {Tesseract: Open Source OCR Engine},
  howpublished = {\url{https://github.com/tesseract-ocr/tesseract}},
  note         = {Version 5.0, released 2021-11-30},
  year         = {2021},
}

@inproceedings{li2023trocr,
  title={Trocr: Transformer-based optical character recognition with pre-trained models},
  author={Li, Minghao and Lv, Tengchao and Chen, Jingye and Cui, Lei and Lu, Yijuan and Florencio, Dinei and Zhang, Cha and Li, Zhoujun and Wei, Furu},
  booktitle={Proceedings of the AAAI conference on artificial intelligence},
  volume={37},
  number={11},
  pages={13094--13102},
  year={2023}
}

@misc{googlebooks2004,
  title        = {Google Books},
  howpublished = {\url{https://www.books.google.co.in}},
  year         = {2004},
  note         = {Accessed: 2025-06-26}
}

@misc{swecha2025,
  title        = {Swecha},
  author       = {{Swecha Community}},
  year         = {2005},
  lastchecked  = {2025-06-26}
}

@article{graves2008offline,
  title={Offline handwriting recognition with multidimensional recurrent neural networks},
  author={Graves, Alex and Schmidhuber, J{\"u}rgen},
  journal={Advances in neural information processing systems},
  year={2008}
}

@inproceedings{10.1007/978-3-031-18913-5_23,
author = {Sun, Cheng and Cheng, Juntao and Du, Cheng},
title = {Semi- and Self-supervised Learning for\&nbsp;Scene Text Recognition with\&nbsp;Fewer Labels},
year = {2022},
}

@inproceedings{li2017scene,
  author    = {Hui Li and Peng Wang and Chunhua Shen},
  title     = {Scene Text Recognition with Deep Convolutional Neural Networks and Recurrent Neural Networks},
  year      = {2017},
}

@inproceedings{zhang2019character,
  author    = {Yue Zhang  et. al},
  title     = {Character Region Awareness for Text Detection},
  year      = {2019},
}

@inproceedings{vaswani2017attention,
  author    = {Ashish Vaswani and Noam Shazeer and Niki Parmar and Jakob Uszkoreit and Llion Jones and Aidan N Gomez and Łukasz Kaiser and Illia Polosukhin},
  title     = {Attention Is All You Need},
  booktitle = {Advances in Neural Information Processing Systems (NeurIPS)},
  year      = {2017},
}

@inproceedings{lee2016recursive,
  author    = {Soochan Lee and Byungjin Choi and Sung Ju Hwang and Jin Young Choi},
  title     = {Recursive Recurrent Neural Network for Text Recognition},
  booktitle = {European Conference on Computer Vision (ECCV)},
  year      = {2016},
  pages     = {35--52},
}

@inproceedings{yang2017learning,
  author    = {Jianqiang Yang and Anqing Guo and Chang Liu and Pengfei Xu and Yanwu Xu},
  title     = {Learning to Read Text in the Wild with Deep Convolutional Recurrent Neural Networks},
  booktitle = {Proceedings of the IEEE International Conference on Computer Vision (ICCV)},
  year      = {2017},
}

@inproceedings{li2019towards,
  author    = {Hongfei Li and Jiwei Li and Tianlin Shi and Jianfeng Gao},
  title     = {Towards Robust Neural Machine Translation with Adversarial Training},
  booktitle = {International Conference on Learning Representations (ICLR)},
  year      = {2019},
}

@inproceedings{xie2020self,
  author    = {Qizhe Xie and Eduard Hovy and Minh-Thang Luong and Quoc V. Le},
  title     = {Self-training with Noisy Student improves ImageNet classification},
  booktitle = {Advances in Neural Information Processing Systems (NeurIPS)},
  year      = {2020},
}

@article{qu2024boosting,
  author    = {Yadong Qu and Yuxin Wang and Bangbang Zhou and Zixiao Wang and Hongtao Xie and Yongdong Zhang},
  title     = {Boosting Semi‑Supervised Scene Text Recognition via Viewing and Summarizing},
  year      = {2024},
}

@article{kiss2024self,
  author    = {Martin Kišš and Michal Hradiš},
  title     = {Self‑supervised Pre‑training of Text Recognizers},
  year      = {2024},
}

@misc{Kittinaradorn2024EasyOCR,
  author       = {Rakpong Kittinaradorn},
  title        = {{EasyOCR}: End-to-End Multi\-Lingual Optical Character Recognition (OCR) Solution},
}

@inproceedings{mathew2025towards, 
title={Towards Deployable OCR Models for Indic Languages}, author={Mathew, Minesh and Mondal, Ajoy and Jawahar, CV}, booktitle={International Conference on Pattern Recognition}, pages={167--182}, year={2025}, organization={Springer} }

@misc{aula2021improvement,
  title={Improvement of optical character recognition on scanned historical documents using image processing},
  author={Aula, Lara},
  year={2021}
}

@article{sun2016blind,
  title={Blind bleed-through removal for scanned historical document image with conditional random fields},
  author={Sun, Bin and Li, Shutao and Zhang, Xiao-Ping and Sun, Jun},
  journal={IEEE Transactions on Image Processing},
  year={2016},
}

@article{ganbold2015history,
  title={History document image background noise and removal methods},
  author={Ganbold, Ganchimeg},
  journal={International Journal of Knowledge Content Development \& Technology},
  year={2015}
}

@ARTICLE{156468,
  author={Mori, S. and Suen, C.Y. and Yamamoto, K.},
  journal={Proceedings of the IEEE}, 
  title={Historical review of OCR research and development}, 
  year={1992},
}

@article{agazzi1993hidden,
  title={Hidden Markov model based optical character recognition in the presence of deterministic transformations},
  author={Agazzi, Oscar E and Kuo, Shyh-shiaw},
  journal={Pattern recognition},
  year={1993},
}

@article{gui2024survey,
  title={A survey on self-supervised learning: Algorithms, applications, and future trends},
  author={Gui, Jie and Chen, Tuo and Zhang, Jing and Cao, Qiong and Sun, Zhenan and Luo, Hao and Tao, Dacheng},
  journal={IEEE Transactions on Pattern Analysis and Machine Intelligence},
  year={2024},
}

@inproceedings{smith2007overview,
title={An overview of the Tesseract OCR engine},
author={Smith, Ray},
booktitle={ICDAR},
year={2007}
}

@article{eddy1996hidden,
  title={Hidden markov models},
  author={Eddy, Sean R},
  journal={Current opinion in structural biology},
  year={1996},
}

@article{sutton2012introduction,
  title={An introduction to conditional random fields},
  author={Sutton, Charles and McCallum, Andrew and others},
  journal={Foundations and Trends{\textregistered} in Machine Learning},
  year={2012},
  publisher={Now Publishers, Inc.}
}

@inproceedings{10.1145/2505377.2505394,
author = {Ul-Hasan, Adnan and Breuel, Thomas M.},
title = {Can we build language-independent OCR using LSTM networks?},
year = {2013},
booktitle = {Proceedings of the 4th International Workshop on Multilingual OCR},
}

@article{binunya2025multilingual,
  title={Multilingual Text Recognition and Assistance for Low-Resource Languages Using Computer Vision},
  author={Binunya, Franck Senu and Zhou, Huabing},
  journal={Open Access Library Journal},
  volume={12},
  number={6},
  pages={1--20},
  year={2025},
  publisher={Scientific Research Publishing}
}

@inproceedings{wolf2018confidence,
  title={Confidence Prediction for Lexicon-Free OCR},
  author={Mor, Noam and Wolf, Lior},
  booktitle={Proceedings of the 2018 IEEE/CVF Conference on Computer Vision and Pattern Recognition Workshops (CVPRW)},
  pages={1--9},
  year={2018}
}

@online{pdl_india,
  title        = {Parliament Digital Library (PDL)},
  author       = {{Lok Sabha Secretariat}},
  year         = {2024},
  url          = {https://eparlib.sansad.in/},
  note         = {Accessed: 2024-08-03}
}

@online{pvs_neva,
  title        = {Punjab Vidhan Sabha Legislative Session and Proceedings},
  author       = {{Punjab Vidhan Sabha}},
  year         = {2025},
  url          = {https://pvs.neva.gov.in/},
  note         = {Accessed: 2025-08-03}
}

@online{ndli2025,
  title        = {National Digital Library of India (NDLI)},
  author       = {{Indian Institute of Technology Kharagpur}},
  year         = {2025},
  url          = {https://ndl.iitkgp.ac.in},
  note         = {Accessed: 2025-08-03}
}

@article{Zeiler2012ADADELTAAA,
  title={ADADELTA: An Adaptive Learning Rate Method},
  author={Matthew D. Zeiler},
  journal={ArXiv},
  year={2012},
  volume={abs/1212.5701},
  url={https://api.semanticscholar.org/CorpusID:7365802}
}

@article{Alkhudhayr2024Deep,
  author    = {Ali Alkhudhayr},
  title     = {Deep Learning In The Era Of Big Data: Foundations, Advances, Applications, Challenges, and Future Directions},
  journal   = {International Journal of Advanced Research},
  volume    = {12},
  number    = {04},
  pages     = {549--552},
  year      = {2024},
  issn      = {2320-5407},
  doi       = {10.21474/IJAR01/18581},
  url       = {https://dx.doi.org/10.21474/IJAR01/18581}
}

@misc{openlibrary,
  title     = {Open Library},
  organization = {Internet Archive},
  year      = {2025},
  url       = {https://openlibrary.org/}
}

@misc{internetarchive,
  title     = {Internet Archive},
  year      = {2025},
  url       = {https://archive.org/}
}

@misc{doab,
  title     = {Directory of Open Access Books (DOAB)},
  year      = {2025},
  url       = {https://www.doabooks.org/}
}

@misc{hathitrust,
  title     = {HathiTrust Digital Library},
  year      = {2025},
  url       = {https://www.hathitrust.org/}
}

@misc{gutenberg,
  title     = {Project Gutenberg},
  year      = {2025},
  url       = {https://www.gutenberg.org/}
}

@book{garris1997impact,
  title={Impact of image quality on machine print optical character recognition},
  author={Garris, Michael D and Janet, Stanley and Klebe, William W},
  year={1997},
  publisher={US Department of Commerce, Technology Administration, National Institute of~…}
}

@inproceedings{deng2009imagenet,
  title     = {ImageNet: A Large-Scale Hierarchical Image Database},
  author    = {Deng, Jia and Dong, Wei and Socher, Richard and Li, Li-Jia and Li, Kai and Fei-Fei, Li},
  booktitle = {Proceedings of the IEEE Conference on Computer Vision and Pattern Recognition (CVPR)},
  year      = {2009},
  pages     = {248--255},
  doi       = {10.1109/CVPR.2009.5206848}
}

@inproceedings{frinken2011co,
  title={Co-training for handwritten word recognition},
  author={Frinken, Volkmar and Fischer, Andreas and Bunke, Horst and Foornes, Alicia},
  booktitle={2011 international conference on document analysis and recognition},
  pages={314--318},
  year={2011},
  organization={IEEE}
}

@misc{shodhganga,
  title        = {Shodhganga: Indian Electronic Theses and Dissertations Repository},
  howpublished = {\url{https://shodhganga.inflibnet.ac.in/}},
  note         = {Maintained by INFLIBNET Centre, India},
  year         = {Ongoing},
  url          = {https://shodhganga.inflibnet.ac.in/}
}

@misc{parliament_digital_library,
  title        = {Parliament Digital Library of India},
  howpublished = {\url{https://eparlib.nic.in/}},
  year         = {Ongoing},
  url          = {https://eparlib.nic.in/}
}

@article{wolf2024self,
  title={Self-training for handwritten word recognition and retrieval},
  author={Wolf, Fabian and Fink, Gernot A},
  journal={International Journal on Document Analysis and Recognition (IJDAR)},
  volume={27},
  number={3},
  pages={225--244},
  year={2024},
  publisher={Springer}
}

@article{abdulnabi2015multi,
  title={Multi-task CNN model for attribute prediction},
  author={Abdulnabi, Abrar H and Wang, Gang and Lu, Jiwen and Jia, Kui},
  journal={IEEE Transactions on Multimedia},
  volume={17},
  number={11},
  pages={1949--1959},
  year={2015},
  publisher={IEEE}
}

@article{shi2016end,
  title={An end-to-end trainable neural network for image-based sequence recognition and its application to scene text recognition},
  author={Shi, Baoguang and Bai, Xiang and Yao, Cong},
  journal={IEEE transactions on pattern analysis and machine intelligence},
  volume={39},
  number={11},
  pages={2298--2304},
  year={2016},
  publisher={IEEE}
}

\appendix

\end{document}